# What Should AI-Based Knowledge Systems Actually Capture? Rethinking Michael Polanyi's and Ikujirō Nonaka's & Hirotaka Takeuchi's concept of „Tacit Knowledge“ as a Prerequisite for System Design and Usage

Malte Rolf Teichmann[1,2*] [0000-0002-9979-4300], Norbert Gronau[1] and Virginie Lettkemann[1]

[1] Chair of Business Informatics, Processes and Systems, Potsdam, Germany
[2] Weizenbaum Institute, Berlin, Germany
malte.teichmann@wi.uni-potsdam.de

**Abstract.** AI-based knowledge systems and large language models are increasingly expected to elicit, preserve, and transfer the Tacit Knowledge (TK) of experienced employees, for instance to counter knowledge loss in complex socio-technical production environments. Some authors even attribute Tacit Knowledge to AI systems themselves. However, such claims rest on an unresolved conceptual question: What exactly constitutes the concept of TK, and which parts of it can be externalized by AI at all? Research on AI and TK management frequently builds on the SECI model by Nonaka & Takeuchi, which assumes that TK can be converted into explicit knowledge. This assumption contrasts with Polanyi’s original understanding of TK as a process that resists complete formalization. This paper employs a critical comparison of both explanation approaches as a prerequisite for building and using AI-bKS. On this basis, unresolved theoretical gaps in explaining the concept of TK are derived, and a research agenda for the future design and usage of AI-bKS is outlined.

**Keywords:** AI-Based knowledge systems, AI in knowledge management, Tacit knowledge, Tacit knowing, SECI model.

## 1 Introduction and Problem Statement

Much of what makes experienced employees valuable is not written down. It consists of insights gained through years of hands-on practice, such as know-how, know-what and situational awareness, and it is lost “before it is ever captured or formalized” when experienced operators retire [1]. This knowledge is bound to the employees who carry it [2] and is at the same time a collective asset embedded in organizational culture [3], [4]. Traditional knowledge management has struggled with exactly this kind of *Tacit Knowledge* (TK). IT-based repositories suit *Explicit knowledge* (EK) but neglect the tacit dimension [5], and employees have been reluctant to codify what they know, for fear of losing power or for lack of time [4]. Recent research therefore turns to AI-based knowledge systems (AIbKS) to address this loss of knowledge [1], [4], [6]. Yet, besides other challenges (see Sec. 2), the same literature concedes that the evidence for an actual transfer of tacit skills remains “only suggestive” and that such systems capture only what experts explicitly communicate [3], [6], [7].

We argue that this gap between potential and realization is not primarily technical, but existing challenges lead back to the concept of *Tacit Knowledge* itself: before AI-bKS to elicit, preserve, and transfer *TK* can be designed, used and evluated, it has to be clarified what *TK* actually is.

Originally introduced by Michael Polanyi, he defines *TK* as the fact that people „[...] know more than [they] can tell“ [8, p. 4]. He assumes that this knowledge exists in people´s heads and is therefore exclusively tied to an individual. In contrast, most concepts and methods [9] for managing *TK* are based on the SECI model presented by Ikujirō Nonaka & Hirotaka Takeuchi [10], which is intended to enable the conversation of *TK* into *EK* in business organizations. Nonaka & Takeuchi argue that the SECI model is significantly influenced by Polanyi´s work. Despite its popularity, the SECI model is not free from criticism: following the initial definition of Polanyi [11], [9, p. 469] points out existing „ineffable element[s]“ of *TK*. According to this interpretation and contrasting to the dualistic view presented in the SECI model, a full externalization of *TK* is not possible. However, a critical look at different papers (e.g., [12], [13]) shows that the reference quality of definitions of *TK* is often questionable and is not limited to the relation of Polanyi and Nonaka & Takeuchi (e.g., [9], [14], [15]).

Taken together, the theoretical frameworks on *TK* presented by Polanyi [8] and Nonaka & Takeuchi [10] are 1.) definitional ambiguities and 2.) the relation of the two theoretical frameworks is being critically discussed. Following this problem statement, the authors derive two research questions (RQ):

*RQ1: How is TK defined by Polanyi and Nonaka & Takeuchi?*

*RQ2: What epistemological and theoretical gaps can be identified by comparing these definitions?*

*RQ3: What implications can be derived from these gaps for future research on AI-based knowledge systems designed to elicit, preserve, and transfer TK?*

The paper is structured as follows: In Sec. 2, we outline central challenges of designing, using and evaluating AI-bKS for eliciting, preserving, and transfering *TK*. In Sec. 3 and 4, we examine and critically analyze the definitions of *TK* provided by Polanyi and Nonaka & Takeuchi to answer RQ1. Sec. 5 compares the provided frameworks for answering RQ 2. Sec. 6 summarises the paper and and adresses RQ 3: it combines the findings to outline open theoretical gaps, a research agenda (Sec. 6.1) and *Recommendations for Design, Usage and Evaluation* (Sec. 6.2) of AI-bKS.

# 2 AI-Based Knowledge Systems and Tacit Knowledge

AI-bKS, and large language models (LLM), are presented as a way to elicit, preserve, and transfer *TK* of experienced employees. For saving *TK*, the literature describes three routes. First, a model can be fine-tuned on the conversations of top performers and thereby capture behaviors they apply tacitly, passing them on as suggestions without stating them as rules [6]. Second, LLM-based conversational agents *elicit* knowledge from experts through generated follow-up questions and phased reflective questioning [7], [16], [1]. Third, assistants on the shop floor prompt workers to reflect on production data and extract the resulting entities and solutions into a knowledge graph [17]. More generally, AI is expected to expand the breadth and depth of *TK* elicitation and to support its externalization [18].

For *storage*, the elicited knowledge is held in knowledge graphs that link workers’ explanations to machines and contexts [17], in semantic rule sets within a knowledge repository [2], or in structured question–answer pairs and text embeddings that are retrieved at run time [1]. For transfer, the reported effects are substantial. A generative AI assistant trained on top performers raised the number of resolved issues per hour by 15% on average and by 30% for less skilled and less experienced workers; agents with two months of tenure performed like agents with more than six months of tenure without AI [6]. Domain experts supported by an LLM produced process models comparable to those of junior analysts in the same time [7], and an agentic LLM system for machine parameter tuning is reported to reduce setup time and trial-and-error operations [1]. Generative AI is therefore claimed to eliminate one of the central hurdles of traditional knowledge management, the “difficulty in transferring” *TK* [4].

On closer reading, however, the same literature gives reason for caution. The evidence that tacit skills are actually transferred remains “only suggestive”, because the capture of TK can only be measured indirectly [6]. Explanations generated by an agentic system were validated only in small-scale review sessions with the company’s own experts [1], and LLM-based elicitation captures only what experts explicitly communicate [7]. One study contains both positions: its literature review presents AI as an enabler for capturing TK, while its interview findings point to epistemic boundaries of AI in reproducing it [3]. Taken together, three main challenges emerge.

The first challenge is that the examined studies do not share a definition of *TK*. At least four usages can be distinguished. First, *TK* is knowledge that has simply not been codified yet. It is defined “in a simplified manner” as non-codified knowledge gained through learning by doing and then converted into 261 if-then rule sets [2]; it is assumed to be extractable from operator logs, manuals and interviews and referred to as “tacit data” [1]; or text that is already written, such as prompts and meeting notes, is itself treated as *TK* [4]. In the second usage, *TK* is a spectrum of which only some forms or types are open to articulation [5], [16]. In the third, it cannot be codified as a set of rules at all [6], rests on contextual, subjective experience that is hard to formalize [19], or is “inherently nonsimulable” [3]. The fourth usage detaches the concept from humans and attributes *TK* to the machine, e.g., as knowledge held “in the weights” of a language model [20], [21], [22]. These usages are not variants of one concept; they exclude one another. What the first treats as a documentation gap that can be closed with sufficient effort, the third regards as closed to codification in principle. The current discourse on “AI-ready” data deepens the problem, because it frames *TK* as something to be translated into computable forms and leaves the conditions under which the underlying practices are constituted unexamined [23].

The second challenge follows directly from the first. If the concept is undefined, it cannot be determined which parts of *TK* are externalizable, and each study draws the line where its own definition places it. One typology holds that relational and somatic

*TK* can be codified to some extent, whereas collective *TK* cannot [5]. Another limits AI-supported externalization to experience-based insights and rules of thumb, excluding intuition and gut feeling [16]. A third assumes that *TK* can be captured entirely in text [1]. Rules of thumb illustrate how far the findings diverge. One study counts them among the forms of *TK* that are amenable to articulation [16], and another converts operators’ experience-based problem-solving knowledge into the already mentioned 261 if-then rule sets [2]. Others hold that TK cannot be codified as a set of rules at all [6], or report that employees lack the vocabulary for what they have learned [24]. The same kind of knowledge thus appears as externalizable in one study and as non-externalizable in the next. There are, moreover, indications that the systems capture something other than *TK*. Experts omit what they perceive as intuitively obvious, and their “invisible actions” remain inaccessible to the AI agents [7]. Refining prompts in a dialogue only combines knowledge that is already explicit [19], and methods such as reinforcement learning from human feedback learn the expressed forms of judgment, not the processes behind them [23]. It therefore remains open whether the systems described above capture *TK*, knowledge that was explicit but undocumented, or merely the outward form of tacit knowing.

The third challenge follows from the first two. If it is unclear what *TK* is and which parts of it can be externalized, it is equally unclear which parts cannot be externalized by AI and where humans remain necessary. All of the examined systems keep humans in the loop: as knowledge managers who check poorly rated entries [17], as “quality keepers” [2], as users who correct generated summaries [16], or as analysts whose critical thinking refines generated models [7]. These roles are introduced pragmatically, as quality control for the system, and are not derived from an account of what AI cannot capture in principle. Where such limits are named, they differ from study to study: intuition and gut feeling that can only be passed on through observation and apprenticeship [16], socialization that relies on human interaction [18], or collective TK that machines cannot circulate because they are not embedded in a social milieu [5]. The question is pressing because AI use may itself weaken the human sources of TK. Top performers contribute fewer original solutions once they are supported by AI [6], employees may adopt AI output by rote without internalizing it [4], and frequent AI updates may render accumulated experience obsolete [24].

# 3 Tacit Knowledge as Understood by Michael Polanyi

## 3.1 Epistemological foundation

Polanyi presents an alternative concept to the Marxist understanding of science, which also serves as a response to *logical positivism* and *empiricism* [15]. *Logical positivism* aims to generate objective knowledge through the transparent application of empirical methods. According to classical test theory, its core quality criteria include reliability (the use of a consistent test instrument with minimal measurement error) and validity (the use of an instrument appropriate for the intended knowledge goal). Polanyi critiques this approach, arguing that the resulting intersubjective interpretability of the research process and outcomes poses the risk of making science subject to control [15].

Polanyi´s work on *TK* is rooted in his fundamental criticism of Marxist philosophy of science and the understanding derived from it in Soviet Russia. According to this, the gain of knowledge no longer served the objective gain of knowledge, but the implementation of the goals of the Communist Party, codified in the respective five-year plan [15]. In contrast to this, he formulated an idea of scientific knowledge whose objectivity is in the attribution of meaning. This means that all supposedly objective knowledge is always based on subjective approaches (e.g. experiences made or world views) of the researcher (or a research community) to the addressed knowledge object (e.g. theories). He describes the emergence of scientific theories as an example [8, pp. 2–18]. This change of perspective also shifts the justification for research efforts a subjectively motivated and experience-induced interest in knowledge that is essentially guided by a scientific passion [8, p. 142 ff.]. He concludes that all human knowledge must be based on *TK*.

## 3.2 Polanyi´s definition of TK

Polanyi´s book *The Tacit Dimension* starts with the popular phrase „we can know more than we can tell“ [8, p. 4]. However, this knowledge is not understood as a knowledge object, but as a process of *tacitly knowing* practical (e.g. concrete manual skills) and theoretical (e.g. the ability to reflect) knowledge. Polanyi uses the example of facial recognition to show that people can recognize certain entities (e.g. faces) based on individual aspects (e.g. physiognomic features) of this entity, although understanding or verbalizing this process is extremely difficult for the individual. Based on the concept of *Gestalt* psychology, his second book *Personal knowledge* distinguishes between *subsidiary* awareness and *focal* awareness, regarding the *states of consciousness* within the exercise of a skill [11, p. 58]. The *subsidiary* awareness aspect marks the physical feedback of the haptic interaction with a material object.

The *focal* aspect of consciousness forms the „merged” [11, p. 58] sum of subsidiary consciously experienced sensory impressions. The example of a pianist illustrates the exclusivity of the respective state of consciousness: as soon as a pianist directs attention to the individual hand movements of the piano playing (*subsidiary aspect*), the piece of music (*focal aspect*) is lost from focus. As a result, the musician will interrupt his playing, as the focus on the act of action (i.e. the piano playing) disappears. To explain the structure of *TK*, Polanyi [8] uses the example of everyday observations. According to his observations, *TK* always contains two different components, which are referred to as *terms*. Based on the theory of anatomy, he defines the first term as the *proximal term* (from Latin *proximus*, meaning close to the center of the body) and the second as the *distal term* (from Latin *distare*, meaning to be separated and distant from the center of the body). The *distal* term marks specifiable knowledge of which people have a concrete and conscious understanding. The *proximal* term (close to the individual), on the other hand, refers to *TK* that is difficult or impossible to communicate. Different *term* relations define possible structures of *TK*:

1.) *Functional structure*: The *proximal term* (e.g. shock syllables) is known to the individual if the individual relies on the existence of the *proximal term* in anticipation of the occurrence of the distal term (e.g. electric shock) 2.) *Phenomenal structure*: The individual becomes aware of the *proximal term* (e.g. appearance of the face) as *TK* when he/she turns his/her attention to the *distal term* (e.g. physiognomic features)

3.) *Semantic aspect*: The individual registers the meaning of the *proximal term* (e.g. shaking the hammer in the hand) for him/herself depending on the meaning attributed to the *distal term* (e.g. hammering a nail)

Polanyi goes on to deductively derive an explanation of the object of cognition of *TK* from the three aspects listed. The *ontological aspect* is described as follows: Through *TK*, the individual establishes a meaningful relationship between the two *terms*. This relationship (or the inherent process of „knowing tacitly“) is equivalent in meaning to the understanding of the particular entity that is constituted as a result of the *term* relationship by the individual. The *proximal term* represents the details of this entity to which the individual directs his consciousness in order to understand or interpret the entity as a whole. In contrast, the attempt to objectify individual elements of an entity leads to a loss of understanding of the entity, as the explication leads to a loss of meaning of the entity (or with Polanyi´s word: „We can see now how an unbridled lucidity can destroy our understanding of complex matters“ [8, p. 18]).

Table 1 summarizes Polanyi´s key points on *TK* based on the outlined foundations.

**Table 1.** Key aspects of *Tacit Knowledge* as understood by Polanyi

| Aspect | Description |
| --- | --- |
| Epistemology | Polanyi´s understanding of TK is rooted in the idea of a radical alternative to the Soviet understanding of science. Everyday examples primarily serve to clarify trains of thought and are often placed in a scientific context. |
| Structure | Polanyi understands TK as an individual ability or process to tacitly knowing. This depends largely on different exclusive states of consciousness (subsidiary and focal) as well as associated attributions of meaning to the respective term relationships (distal and proximal). |
| Objectivity | Cognitive interest as the basis of objective knowledge is always subjective. As a result, all objective knowledge gained in the cognitive process is dependent on the underlying TK or the associated interpretation of the term relationship. Objective knowledge is thus subjectively constituted. |
| Explicability | TK can be explicated to a certain degree. Since the ability to tacitly knowing is the basis for all EK, the attempt at complete explication results in the lasting destruction of the knowledge entity. |

### 3.3 Critical Perspectives on Polanyi

The demarcation between Polanyi´s approach and the Marxist understanding of science is reflected in an alternative understanding of *objective knowledge*, which questions its objective existence in the sense of reality existing independently of humans [15], [25]. Secondly, the reframing of *objectivity* changes the understanding of scientific knowledge objects, processes and interests [15], [25]. Thirdly, Polanyi is primarily concerned with science as an application field, but uses everyday examples in his argumentation [15]. One of the most popular examples is human cycling, on the basis of which the emergence *of tacit rules* of human action are derived. This argument [15], [26], [27], [28] raises a number of challenges outlined below.

**(Objective) knowledge as a mystical and faith-based entity.** The examination of (scientific) knowledge in *Personal Knowledge* can undoubtedly be regarded as extremely detailed. At the same time, Polanyi himself dampens the expectations of his book with the following quote in the foreword: „*Personal knowledge is an intellectual commitment, and as such inherently hazardous. Only affirmations that could be false can be said to convey objective knowledge of this kind. All affirmations published in this book are my own personal commitments; they claim this, and no more than this, for themselves“.* [11] (Preface). Taking an epistemological perspective, [25], drawing attention to Polanyi´s other philosophical books *Science, Faith and Society* and *Meaning*, elaborates a fundamental critique of the understanding of *objectivity* indicated in the quote. In Polanyi´s argument, individual and collective belief is the source of knowledge. Belief is equated with an external, hidden and metaphysical reality that cannot be rationally evaluated or measured. Ray [25] declares the definition of reality conveyed by this and the associated cognitive processes to be mysticistic: Polanyi defines an understanding of *objective knowledge* that can – remotely – be compared with a conceptual understanding of *objectivity* in the radical constructivist philosophical sense: Reality is created or *constructed* by individuals or their interpretations of their sensory impressions. The respective attempts to explain the object of cognition shape the individual´s perspective on reality – and thus reality itself.

**Scientific knowledge acquisition.** In his earlier works, Polanyi describes scientific progress as intuitively driven. Following [15], this *intuition* cannot be grasped rationally and is incomprehensible to those who do not belong to a scientific community. It is constantly apparent that the term *intuition* is too close to the craft. Polanyi does not want to devalue this, but he does want to clearly differentiate science from it. The demarcation is introduced with the help of the idea of an individual *tacit coefficient* (which steadily replaces the term *intuition* as it emerges in further works) of scientific theory, which describes individual aspects or attempts to explain reality [15]. According to the argumentation of Polanyi, this coefficient is based on (scientific) experiences which (following the *Gestalt*) are transformed into a collective meta-understanding of a corpus of scientific knowledge. This corpus represents the (metaphysical) body of knowledge of a science and is, in principio, both an object of knowledge, a source of knowledge and a motivation for the individual to research this knowledge. By drawing on intrinsic motivation, personal insights and individual interpretations, members familiar with the corpus of knowledge are able to identify potentially relevant findings or underlying research desiderata [15], [25]. Gaining scientific knowledge thus aims at recognizing a truth in a diffuse metaphysical body of knowledge that has emerged because of a *Gestalt*-oriented transformation of collective experiences into a meta-knowledge. In other words, the existence of metaphysical truth is assumed to be the source of objective truth. Following this argument, an „objective truth” isn’t explainable in its entirety by operationalizable empirical methods.

**Rule controversy.** Polanyi assumes that human action is guided by rules that a person follows but does not understand [11]. He e.g. mentions the swimmer who does not sink and the cyclist who does not fall over. The latter in particular is often used as a reference for the existence of these *tacit* rules e.g., [29]. [15] points out a possible *category mistake* in the argumentation here: rules basically serve to describe observable regularities of a natural phenomenon or an action as objectively as possible. Statements about future events can be derived from this description. However, the principle of *observing rules* proposed by Polanyi positions the idea of human action guided by *tacit rules*. Defined as descriptive descriptions of reality, however, rules depend on observed phenomena and not vice versa. Otherwise, man-made rules would determine, e.g., the course of stellar orbits [15]. Regarding professional practical action, [28] also argues: if man-made rules are understood as the practical implementation of *TK* (in the sense of action-guiding regulations), the latter acquires the status of the „new ghost in the machine“ [28, p. 12]. Following a rule requires the individual to actively engage with it, which includes recognizing mistakes and adapting the action as a result. *Tacit rules* that are active in individual action cannot exist, as the individual cannot reflect on them by definition [15]. If, on the other hand, an attempt is made to consciously explicate these rules, Polanyi speaks in the second example of a „number of other factors to be taken into account in practice which are left out in the formulation of this rule“ [11, pp. 51 and 52]. He defines this as further set of *tacit rules*. The implementation of the initially explicated rules is therefore again dependent on the latter. This process repeats itself potentially infinitely – which, however, is the end of Polanyi´s explanation of *tacit rules*. Specifically, he avoids making a binding statement on the question of how an individual finally develops (explicit) rules, as there is always an aspect that cannot be explained [15], [26]. In summary, there is no elaborate description of the development process of *TK*. With reference to [27], this is due to the fact that Polanyi´s theory focuses primarily on the discovery of *TK* and not on its creation or knowledge acquisition at an individual level. There is just no explanatory approach.

# 4 Tacit Knowledge as Understood by Nonaka & Takeuchi

## 4.1 Epistemological foundation

Nonaka & Takeuchi´s epistemology builds on the foundations of Japanese philosophy. An essential part of the argumentation consists in the clear demarcation of Western and Japanese philosophical traditions. The former assumes a separation of subject (human being) and object (nature, knowledge, etc.), an idea rooted in the *Cartesian dualism*. The dualism assumes a unity of both entities (e.g. human and nature). This also applies to body and mind, whereby, in contrast to Western philosophy, theories and models lose their significance in the execution of actions, as these are embodied in the actions of man himself [10, pp. 27–30]. Following these principles, the authors define *knowledge as justified belief:* „[...] knowledge as *a dynamic human process of justifying personal belief toward the“truth.”*” [10, p. 58], italic in original. Following this, they develop a model for knowledge creation in companies, placing the *ontological* and *epistemological dimensions* of organizations at its core [10, p. 57]. The *ontological* *dimension* marks the company level at which knowledge is generated (individual, group, company, company interaction). According to this argumentation, all knowledge of an organization is created in the individuals who are members of this organization. Consequently, the former cannot independently generate knowledge without the latter. The organizational goals are defined as follows: 1) supporting individuals in their individual knowledge creation and 2) expanding and anchoring this knowledge within the organization [10, p. 59].

## 4.2 The SECI Model´s definition of TK

Following Polanyi [8], Nonaka & Takeuchi argue that the *epistemological dimension* of organizational knowledge comprises *TK* and *EK. EK* is rational and objective knowledge that describes the past or the present without context. This knowledge can exist context-free in theories (understood as abstract attempts to explain reality) or data. The systematic representation takes place in numbers or words [30], thus achieving intersubjective comprehensibility. In the form of data or numbers *EK,* can be processed by a computer and stored in databases [10, p. 60]. In contrast, *TK* is defined as (sometimes embodied) knowledge that arises in concrete actions or experiences. Due to its application orientation, Nonaka & Takeuchi primarily understood it as situation-specific knowledge. Polanyi´s orientation towards the *Gestalt*-approach and his basic idea of integrating images or patterns into a superordinate understanding is briefly outlined. The SECI Model also references to the philosophical approach inherent in Polanyi´s argumentation, which Nonaka & Takeuchi literally elevate to a practical level: „ [...] it is also possible to expand this idea[s] in a more practical direction“ [10, p. 60]. Following this basic assumption, the authors formulate the idea that the *conversion* of *TK* into *EK* [10, p. 11] will make the former available company-wide.

*TK* is embedded (or „rooted in […]“ [10, p. 8] in the experiences, actions, emotions and values of individuals, „context-specific [...], subjective and physical [...]“ [10, pp. 59–60]. The usage of *TK* is bound to the situation and the action taking place in it. These characteristics make it difficult to formalize and communicate. *TK*, on the one hand, encompasses a *cognitive dimension*, which, drawing on the work of Johnson-Laird [31], includes mental models, schemas, attributions, and expectations. These cognitive models are shaped by individually created and manipulated analogies of one´s understanding of the world: they form the basis of individual interpretation and anticipation processes of reality and thus determine the individual´s perception of the world [10]. Verbalization is difficult, but at the same time represents a kind of knowledge mobilization process. The *technical dimension* marks the presence of informal and difficult-to-describe technical elements that comprise concrete „know-how, crafts and skills“ [10, p. 60]. These skills are acquired over years of practical experience, whereby the explication of explanatory models, principles of action or logical sequences by the person acting is rarely possible (see also Nonaka [30]).

[10] describe the creation of knowledge (see also [30, p. 8]) as a complementary interaction process between *TK* and *EK*. They understand this process as *knowledge conversion* [10, p. 63] and distinguish between the four following conversions:

*socialization* (*TK* to *TK*), *combination* (*EK* to *EK*), *externalization* (*TK* to *EK*) and *internalization* (*EK* to *TK*). Table 2 summarizes [10] key aspects on *TK*.

**Table 2.** Key aspects of *Tacit Knowledge* as understood by Nonaka & Takeuchi

| Aspect | Description |
| --- | --- |
| Epistemology | Nonaka & Takeuchi aim to formalize the basic ideas of Japanese companies with regard to a knowledge-creating organization in a model. The examples used are primarily taken from the area of product conception and development. |
| Structure | Nonaka & Takeuchi understand TK primarily as an entrepreneurial resource that is to be made available to the company by externalizing personal knowledge. TK has a cognitive (e.g. mental models, paradigms, etc.) and a technical (e.g. craft techniques) dimension. TK has an object character here. |
| Objectivity | Following the chosen epistemological approach, the correctness of knowledge is determined in a (collective) attribution process. Personal beliefs of a person or a group plays an essential role in this process. Believed knowledge is true. |
| Explicability | Understood as externalization, the explication of TK is possible using metaphors and analogies. The concepts formulated in this way can be further codified, e.g. through modeling. The externalization or making available of TK about different levels of the company is one of the central points of the model. |

## 4.3 Critical Perspectives on Nonaka & Takeuchi

**True beliefs as objective knowledge.** Nonaka & Takeuchi [10] base their work on overcoming the duality between body and mind. To this end, they propose a change of perspective from Western to Japanese philosophy. According to [32] the reference of western philosophy is limited to secondary sources. In particular, [32] view the hegemonic reference to Russel´s [33] *A History of Western Philosophy* critically, because Russel´s work is primary oriented towards the philosophy of Hegel and Nietzsche. Additionally, western philosophers are also concerned with overcoming the *Cartesian dualism*, which [10] ignored in their argumentation. Their continued focus on Japanese philosophy results in the statement that knowledge is a form of *justified belief*. [25] (who also criticizes Polanyi´s mysticism) evaluate the statement of *justified belief* critically, because Nonaka & Takeuchi place the objectivity of knowledge in the attributions of „truth”. In this context, [34] criticizes the example of kneading techniques and the development of a bread-baking machine for *socialization*: A manager may promote certain requirements for the machine or specific characteristics of what constitutes baking a „tasty bread” as a collective „true belief” (and therefore true knowledge) among a group of product managers. However, regardless of whether the group accepts this belief as true knowledge, the fundamental chemical requirements for producing tasty bread remain unchanged. Consequently, collectively accepted beliefs labeled as „true knowledge” can still be false if essential factors (such as proper yeast proofing times) are overlooked. With regard to the knowledge *conversions*, [35] raise the question of how the „truth” of knowledge can be determined by the object itself when its articulation (such as in a metaphor) contains experiences, values, and norms – elements that represent the subjective truths of the individual but not always objective characteristic of that object? Building on philosophical discussions, [25] highlights the lack of engagement with the findings of Western social sciences, particularly introspective and behaviorist perspectives on knowledge creation. Similarly, [36] points out the neglect of cognitive knowledge. Despite emphasizing the importance of the learning individual as the starting point for knowledge creation in organizations, [10] make no attempt to explain human learning processes [32].

**Interpretation of Polanyi´s definition of TK** Nonaka & Takeuchi [10] attribute a *cognitive* and *technical dimension* to *TK*. Various authors see this as a fundamental departure from Polanyi´s original definition. Criticisms range from a simplified representation to a complete misinterpretation [9], [15], [25]. Polanyi basically defines *TK* as the process of *tacitly knowing*. Nonaka & Takeuchi define it, in contrast, as a *knowledge object* [9], [34]. Subsequently, the human body as an essential operative element, *TK* (e.g. in piano playing) is also not sufficiently considered in the SECI model [9]. The model is also based on observations of Japanese companies, in which many explicit facts are expressed *implicitly* due to the peculiarities of Japanese language. Nonaka & Takeuchi´s lack of terminological differentiation between *tacit* and *implicit* knowledge means that the former also includes the latter. However, Polanyi does not originally assume that: [15] and [9] see the introduction of a *cognitive dimension* (e.g. through the reference on Johnson-Laird´s [31] *mental models*) as a central element of Nonaka & Takeuchi´s understanding of *TK* critically. Although Nonaka [30] and Nonaka & Takeuchi [10] assign a central role to [31] in their theory, they do not provide a precise description of the introduced *mental models*. [31]´s publication spans 506 pages, and the lack of specific page references in [30] and [10] raises questions about the quality of their interpretation. [25] analyses in detail how this counteracts Polanyi´s original idea of non-communicable *TK* elements: according to [10], these elements are to be understood as a type of „tacit cognition“ that guides a person´s actions. This takes place in a language of its own that only the individual understands and can be translated into concrete rules or if-then relationships, which makes it possible to pass it on between individuals. The SECI Model reinterprets „Non-communicable“ as „difficult“ to communicate, making the associated operationalizability the strength of the model [25]. This reinterpretation is crucial for e*xternalization*, as it allows *TK* to become accessible to organizations through its transformation into *EK*. With this reduction to cognitive (and thus „translatable“) models, [10] oppose Polanyi, who always ascribes a necessary *tacit* component to the use, sharing and circulation of *EK* [9]. This also applies to highly theoretical knowledge, as Polanyi [8] himself explain. In his understanding, the complete formalization (as proposed by the SECI model) of cognitive models represents „destroyed“ knowledge.

**Fundamentals and derivation of knowledges conversions.** The *knowledge spiral* proposed by Nonaka & Takeuchi [10] is essentially based on the SECI model and the therein defined *knowledge conversions.* As proposed by the authors, the origin of knowledge lies at the individual level and spreads in a spiral across the ontological levels of a company. The concept of *conversion* is criticized by various authors: In the SECI model, e.g., the articulation of *TK* from person one by metaphors results in a conversion to *TK* in person two. [9] argues that an articulation is not the same as a transformation (or possibly not even a transfer). Taking up the concept of transformation, the question is whether *socialization* and *combination* are not more about an exchange than the *conversion* of knowledge [34], [36]. [32] raises the question of whether the declared goal of *externalization* might not be a (re-)presentation of knowledge rather than the creation of new knowledge. Ultimately, the idea of knowledge *conversion* does not take up the option of reusable knowledge [36]. [30] and [10] define *conversions* as part of a theory of organizational knowledge creation. However, the used examples of real case studies of Japanese companies are primarily best-practice and therefore only cover a small part of the often-reciprocated use case of *product development*. There is no consideration of, e.g. failed innovation attempts and the resulting conclusions for the model. The aim of theories to describe, explain and predict real-world correlations (i.e. including failed attempts) is therefore not fulfilled [32]. In this context, [10] derive the *conversions* by interpreting the observed reality. [37] critically assesses the example of bread kneading: [10] attempt to formulate a complex craft technique as an interplay of „if-then“ rules. Although these rules can be explicated to a certain extent, at the same time the production process depends essentially on embodied knowledge activated by haptic sensory impressions (e.g. sensing dough). In the Polanyian tradition, this physical act cannot be verbalized.

# 5 Comparing Polanyi and Nonaka & Takeuchi

Comparing the outlined frameworks, two central challenges arise: First, it reveals that the presented understandings of TK differ fundamentally when considering their epistemological context: while [8] develops an alternative concept of science from a philosophical standpoint, [10] focus on a practical approach to knowledge utilization, aiming to create a model relevant to organizational practice. [8] supports his arguments with (partially fictional) everyday examples, such as cycling, to illustrate his reasoning. In contrast, [10] use real innovation processes to visualize their thought processes and draw conclusions, such as knowledge conversions, for their own model. Additionally, the underlying theoretical traditions differ: [8] draws heavily on *Gestalt* psychology, whereas [10] are primarily influenced by [8] framework and expand it with mental models. Table 3 compares the epistemological perspectives.

**Table 3.** Compared epistemological perspectives on *Tacit Knowledge*

| Criteria | Polanyi [8] [11] | Nonaka & Takeuchi [10] |
| --- | --- | --- |
| Discipline | Philosophy | Knowledge management |
| (Epistemological) motivation | Criticism of positivism and the Marxist understanding of science | Using Japanese philosophy to tackle the Cartesian dualism in knowledge management |
| Defined research objective | Formulation of a counterproposal to existing scientific practice | Development of a model to enable the dissemination of *TK* |
| Target dimension and group | The nature of science, its members and their self-image | Companies, practitioners from the field of organizational knowledge management |
| Underlying empiricism | Examples from everyday life to support the argument | Examples from real innovation processes |
| Theoretical tradition | Gestalt psychology | *TK* according to Polanyi and mental models according to [31] |

Regarding their theoretical reference to Polanyi´s work, Nonaka & Takeuchi make the following claim in *The Knowledge-Creating Company*: „As for the epistemological dimension, we draw on Michael Polanyi´s (1966) distinction between tacit knowledge and explicit knowledge” [10, p. 59]. However, the outlined characteristics of their definition of *TK* suggest that the claimed relevance is not fully reflected in the reference quality. For instance, Polanyi defines knowledge as the ability to know something tacitly, emphasizing a process-oriented understanding. In contrast, Nonaka & Takeuchi view *TK* as an organizational resource that can be managed and controlled through knowledge management. Here, knowledge is treated as an object. While this distinction may stem from their differing epistemological approaches and disciplinary backgrounds, Nonaka & Takeuchi often abbreviate or overlook key aspects of Polanyi’s understanding. E.g., they state that knowing something „[...] is to create its image or pattern by tacitly integrating particulars. To understand the pattern as a meaningful whole, it is necessary to integrate one’s body with the particulars” [10, p. 60]. However, they do not address Polanyi´s concepts of consciousness or his constructive terms of *distal* and *focal* awareness [11, pp. 57–60]. Table 4 compares the characteristics of *TK* as defined by Polanyi [8] [11] and Nonaka & Takeuchi [10].

**Table 4.** Compared characteristics of *Tacit Knowledge*

| Criteria | Polanyi [8] [11] | Nonaka & Takeuchi [10] |
|---|---|---|
| Definition | Process-oriented tacit knowing | Object-oriented, TK as a resource |
| Carrier | The individual | First individual, then organization |
| Central concepts | Subsidiary and focal awareness, Proximal and distal terms | Knowledge conversions |
| Structure | Distal and proximal terms and their relationships determine structure | Cognitive (e.g. schemas, models) and technical dimension (e.g. skills) |
| Objectivity | All objective knowledge is constituted by individual interpretations | Objective knowledge is defined by truth attributions |
| Explicability | Partially possible, complete explication destroy knowledge | Fully possible, e.g. via metaphors and analogies |

Second, both frameworks face two similar challenges when their approaches are considered simultaneously. On the one hand, the definition of “objective” knowledge is questionable. In *The Tacit Dimension*, [8] (Preface) repeatedly emphasizes the inherent subjectivity of knowledge and its nature as a belief-based entity (see his remarks on the role of religion [8, p. 92]). [10] take a similar stance, where subjective, *justified* *belief* determines the „truth” and, consequently, the objectivity of knowledge [10, p. 58]. As a result, both theoretical frameworks struggle with the challenge of providing a concept of “objective” knowledge decoupled from mysticism or beliefs.

One the other hand, both works reveal gaps in their theoretical frameworks when it comes to providing viable explanations for the emergence of *TK* at the individual level. For instance, the primary aim of the SECI model (and its associated *knowledge spiral*) is the utilization of *TK* through its *conversion* across various organizational levels. While the individual´s *TK* is acknowledged as a critical starting point, [10] focus on its transfer rather than its creation. [8], on the other hand, seeks to create an alternative to the Marxist understanding of science, which he perceives as driven by utilitarianism [15]. His focus is on defining a concept of knowledge with new epistemological positions, rather than explaining how knowledge is obtained. In other words, [8] prioritizes explaining what knowledge is, rather than how it is acquired. As a result, both approaches appear theoretically incomplete as Table 5 shows.

**Table 5.** Open theoretical gaps

| Gap | Polanyi [8] [11] | Nonaka & Takeuchi [10] |
| --- | --- | --- |
| Definition of „objective“ knowledge | Knowledge exists as faith-based and mystical knowledge, which serves as an object and a source of knowledge at the same time | Knowledge is defined as such through the attribution of truth, which emerges from justified belief in the object of knowledge |
| Development of *TK* on an individual level | The rule controversy shows that neither the emergence of action-guiding tacit rules nor the individual development of *TK*, has been sufficiently explained | Knowledge conversion explains the transformation of TK into EK organizationally, but not individually; socialization and internalization remain theoretically weak |

# 6 Summary, Open Theoretical Gaps and Research Agenda

This paper provides a critical overview on the definitions of *TK* developed by [8] and [10] as prerequisite for designing and using AI-bKS. However, further conceptual research is necessary, particularly due to limitations within the reviewed approaches.

## 6.1 Open Theoretical Gaps and Research Agenda

Both perspectives face significant limitations: Polanyi struggles to explain how TK emerges and functions in practice, while the SECI model risks oversimplifying tacit knowing into explicit codification. Two overarching theoretical gaps remain: 1.) Both theories tie their definition of *Objective Knowledge* to belief or truth-attribution, raising unresolved epistemological questions and 2.) Neither framework adequately explains how TK arises and develops at the individual level.

From this analysis, two central RQ addressing the definition of *TK* emerge:

*Central RQ1:* On what understandings of objective knowledge can a definition of TK be based without getting lost in metaphysical or faith-based perspectives?

*Central RQ2:* Which theories can provide explanations for the creation of TK on an individual level?

Since the creation of *TK* is fundamentally understood as the acquisition of knowledge [10], a further theory-oriented examination of this knowledge acquisition process is a next possible step. One possible response to the lack of learning theory integration in [10], as noted by [34] and [32], could be the inclusion of this theories (e.g., [12]). A clear definition of objective *TK* specifies the object that such systems are meant to elicit, codify, and transfer. An account of how TK is created at the individual level, in turn, indicates which parts of it can be articulated at all and which remain bound to the learning process of the person, and therefore where humans have to remain in the loop. The following research agenda (Table 6) translates both gaps into research recommendations for the usage, design and evaluation of AI-bKS.

**Table 6.** Research Agenda with central issues and research recommendations.

| | |
|---|---|
| | ***Tacit Knowledge Elicitation*** |
| Conceptual | Clarification of which aspects of TK AI actually capture: observable outcomes and expressed forms versus the conditions that make knowing possible [23], [6], [3] |
| | Development of explicit working definitions of TK in AI studies that distinguish human TK from written text and implicit model representations [2], [4], [20], [21], [22] |
| | Identification of valid indicators of whether TK has been captured, beyond users' self-assessment and proxy measures [16], [6], [1] |
| Methodological | Investigation of how AI-based elicitation can reach knowledge that is not verbalized (invisible actions, elements perceived as obvious, embodied skills) [16], [7], [1] |
| | Investigation of what is captured when AI learns from behavioral or process data without articulation, compared with dialogue-based elicitation [6], [1], [21] |
| | Investigation of how AI-generated questions and answer options steer what experts externalize [16], [24], [19] and Identification of approaches for eliciting TK that is distributed across several persons or held collectively [7], [5], [3] |
| Social | Investigation of how GenAI affects employees' motivation to share or codify their TK, including the fear of being replaced [4], [17], [18] |
| | Investigation of how age, career stage and familiarity with AI shape the elicitation of TK via AI [3], [16], [24] |
| | Determination of ethical boundaries for capturing employees' TK through AI (e.g. analyzing prompts and queries, power relations, consent) [4], [5], [17] |
| | ***Tacit Knowledge Preservation*** |
| Representational | Investigation of which forms of representation (e.g., rule sets, knowledge graphs) retain which contextual and situational aspects of TK [5], [17], [2], [1], [23], [20] |
| | Identification of ways to store the context in which knowledge originated (situation, person, conditions) together with the stored knowledge [17], [23], [24] |
| | Investigation of how human-derived TK and AI-generated EK can be integrated in knowledge systems [4], [18] |
| Quality | Investigation of validation mechanisms (e.g., human-in-the-loop) for knowledge stored by AI and of their effect on knowledge quality [4], [16], [17], [2] |
| | Investigation of how organizations can retain control over knowledge held in and passed on by GenAI models (e.g., privileged and proprietary knowledge) [1], [4] |
| Temporal | Investigation of how AI-held knowledge can be kept up to date and how outdated practices are detected [6], [2], [24] |
| | Investigation of TK decay caused by rapid AI change and of the role of knowledge inertia [24] and the long-term effects of AI use on the stock of human TK in organizations [3], [6], [20] |
| | ***Tacit Knowledge Transfer*** |
| Epistem. | Identification of the forms of TK that require human-to-human socialization and of a complementary role of AI in these settings [5], [18], [3], [23] |
| | Examination of claims that GenAI removes barriers to transferring TK against what is actually passed on (patterns of behavior versus social meaning) [4], [23], [3], [19] |
| Trust | Investigation of how knowledge embedded in AI models can be made comprehensible and contestable for the people who receive it [21], [22], [1] |
| | Investigation of how employees calibrate their trust in knowledge received from AI (deference versus verification) [24], [3], [4] |
| Organiz. | Investigation of the organizational conditions (leadership, culture, articulation and validation routines) under which TK becomes collective knowledge [24], [18], [3] |
| | Investigation of the risks of over-reliance on GenAI in knowledge transfer and onboarding (e.g., assimilation into the organizational culture) [4] |
| Development | Investigation of how TK emerges in employees' interaction with AI (,, prompting strategies, judgment boundaries) [24] |
| | Investigation of whether AI-mediated transfer leads to internalized knowing on the recipient side or to adoption of outputs without understanding [4], [6], [18] |
| | Investigation of how AI use affects the development of TK at the individual level (e.g. novices, homogenization, filter bubbles) [24], [19], [6], [3] |

## 6.2 Recommendations for Design, Usage and Evaluation of AI-bKS

Table 6 outlines what remains to be researched before TK can be adequately addressed by AI-bKS. Nevertheless, such systems are already being developed, and general-purpose LLMs are already used by employees in their daily work [4], [24]. The analysis in this paper therefore allows a first answer to the question posed in the title, namely what AI-bKS can actually capture, and to the three challenges identified in Sec. 2: The two frameworks disagree on the nature of TK but read together they delimit what AI-bKS can address. Following [8], tacit knowing is a personal process in which the individual integrates *subsidiary* cues into a *focal* whole. It can be explicated only partially, and complete explication would destroy the understanding it rests on. Tacit knowing itself therefore cannot be captured by any system. Following [10], TK can nonetheless be articulated in part, e.g., via metaphors and analogies (Table 4), and its use is bound to the situation in which it takes place. Within these limits, AI-bKS can capture three things:

a. Undocumented *EK*, i.e., knowledge that experts can state when asked but have not yet written down;
b. Articulable portions and traces of tacit knowing, such as rules of thumb, expressed judgments, and patterns of behavior;
c. The context in which knowledge was applied.

Beyond capturing, AI-bKS can

d. support the conditions under which individuals develop their own TK. They cannot take its place.

For those who *design* AI-bKS, this distinction implies that a system should be described by what it actually captures rather than labeled as capturing *TK*. The bread-kneading example illustrates the difference between (a) and tacit knowing [10]. Kneading times, sequences of steps, and rules of thumb can be stated by a baker on request and could thus be elicited by a conversational agent. Such knowledge was never tacit but merely undocumented, which also applies to the if-then rule sets derived from operators’ experience in [2]. What the baker relies on subsidiarily, the feel of the dough in the hand, only becomes visible in performance and, in the Polanyian tradition, cannot be verbalized [37]. It corresponds to the “invisible actions” and elements perceived as intuitively obvious that remain inaccessible to AI agents [7]. Elicitation designs based on dialogue [1], [7], [16] therefore mainly reach (a) and the articulable part of (b). Refining prompts only recombines knowledge that is already explicit [19], and learning from feedback captures the expressed forms of judgment rather than the processes behind them [23]. Designs that learn from behavioral data [6] capture traces of tacit knowing in the sense of (b), but not the knowing that produced them. Since the use of TK is bound to situations, designs should moreover preserve (c), the context in which captured content originated, instead of translating it into context-free, “AI-ready” data [23]. Finally, a system that builds on the SECI model [10] while referring to [8] should make its choice explicit. [10] claim to draw on [8] distinction but do not take up his concepts of awareness [11], and AI-bKS research inherits this ambiguity. Claims that models themselves hold TK [20], [21], [22] likewise require a concept of their own, as [8] binds TK to the individual.

For organizations that *use* AI-bKS or general-purpose LLMs, the second gap is decisive. Neither framework explains how TK develops in the individual. [8] rule controversy leaves the emergence of action-guiding tacit rules open, and in the SECI model, socialization and internalization remain theoretically weak (Table 5). As long as this is the case, AI-bKS cannot be assumed to transfer TK. In the sense of (d), they can at best create conditions under which recipients develop their own TK through practice. They should therefore accompany socialization and internalization rather than replace them, e.g., by prompting workers to reflect on their own practice [17] or by complementing human-to-human socialization [18]. Some forms of TK, such as intuition, can still only be passed on through observation and apprenticeship [16]. From this perspective, the roles of humans in the loop (Sec. 2) follow from what AI cannot capture. Experts remain sources whose knowing can only be partially elicited, recipients remain learners, and socialization remains a human setting. These roles are not merely quality control for the system. [8] account also explains why the use of AI itself affects which TK employees develop. In his example of the hammer, the sensation of the hammer in the hand is not attended to for itself. It is known subsidiarily and receives its meaning from the *focal* task of driving the nail (Sec. 3.2). An AI tool that is used regularly can become part of *tacit knowing* in the same way. Employees then attend from the tool’s suggestions to their task, and what they come to know tacitly includes the tool. This perspective accounts for the risks identified in Sec. 2 (e.g., top performers contribute fewer original solutions once they are supported by AI [6] or employees may adopt AI output by rote without internalizing it [4]). Usage should therefore preserve occasions for practice that does not depend on the tool. Regarding the first gap, stored or generated content should moreover be treated as knowledge that particular experts confirmed under particular conditions, not as objective fact. This keeps users’ trust in AI-provided knowledge calibrated.

An AI-bKS should *evaluate* which of (a) to (c) a system captures, instead of counting all elicited content as *TK*. The first gap further affects how captured content can be validated. Both frameworks ground objectivity in subjective attribution, of meaning for [8] and of truth for [10] (Sec. 6.1). Expert validation is consequently a social attribution process, and its result can be wrong. [34] critique of the bread-baking example shows that a belief accepted as true by a group can still be false if essential factors such as proofing times are overlooked. Agreement between AI output and expert judgment [1] therefore measures consensus rather than correctness. Systems should document who confirmed an entry under which conditions, and evaluations should complement expert agreement with outcome-based measures such as process indicators [1], [2]. The second gap affects what counts as successful support in the sense of (d). If TK must develop in the recipient, acceptance of the system’s output is not a sufficient indicator. Evaluations should instead examine over time whether recipients can act competently without the system.